\documentclass[journal]{IEEEtran}
\usepackage{amsmath,amsfonts}
\usepackage{bm}
\usepackage{amssymb}
\usepackage{algorithmic}
\usepackage{algorithm}
\usepackage{array}
\usepackage{subcaption}
\usepackage{textcomp}
\usepackage{stfloats}
\usepackage{url}
\usepackage{verbatim}
\usepackage{graphicx}
\usepackage{booktabs}
\usepackage{cite}
\usepackage{makecell}

\begin{document}

\title{Expanded Capabilities of Isoperimetric Robots through Eulerian Routing}

\author{
    Jacob Ledesma\IEEEauthorrefmark{1}, 
    Mihai Stanciu\IEEEauthorrefmark{1}, 
    Spencer Stowell, 
    Kaden Paxton, 
    Nathan Usevitch
    \thanks{\IEEEauthorrefmark{1}Jacob Ledesma and Mihai Stanciu contributed equally and are co-first authors.}
    \thanks{$^{1}$All authors are with the Ira A. Fulton School of Engineering, Mechanical Engineering Department, Brigham Young University, Provo, Utah, US}
    \thanks{Corresponding author: {\tt\footnotesize nathan\_usevitch@byu.edu}, (801) 422-0814}
    }

\maketitle

\begin{abstract}
Isoperimetric truss robots are soft robots that change shape by redistributing edge length using roller actuators located on their nodes while conserving perimeter. Current construction methods route structural members into triangles, limiting material transfer to individual planar faces, and restricting designs to graphs composed of triangles sharing no edges. We propose Eulerian routing for isoperimetric robots, which allows individual tubes to span multiple nonplanar edges. For minimally rigid graphs with 4–8 nodes, Eulerian routing increases the number of constructable graphs from 6 to 406. Inverse-kinematics simulations show that isoperimetric robots made with fewer total tubes can achieve a larger reachable workspace and that routing also affects manipulability of an end effector. We characterize how torsion affects tube stiffness and build a double-tube tetrahedron that performs punctuated rolling locomotion, demonstrating the feasibility of Eulerian-routed robots. We also construct a single-tube octahedron and compare it with a discrete-triangle octahedron. The single-tube octahedron achieves greater shape change but requires greater motor torque to overcome tube twisting and carries less load because of structural asymmetry and added weight. Eulerian routing enables more diversity in both the robots that can be constructed and the reachable shapes for individual robots. 

\end{abstract}


\section{Introduction}

Soft isoperimetric truss robots are a class of untethered, inflatable robotic structures that locomote and perform tasks by actively changing their shape  \cite{usevitch_2020_untethered}. These robots are made of a set of inflated, thin-walled fabric tubes that serve as the primary structural members, and a set of motorized rollers that serve as the joint. This robotic system can extensively reshape itself by moving material between the edges of the robot by driving the rollers, without relying on linear actuators that extend or retract, as with other robotic trusses \cite{miura_1985_variable, jeong_2018_variable, spinos_2021_topological}.  This approach benefits from the robustness of using compliant materials absent in variable geometry trusses (VGT) that use rigid linear actuators.

Existing isoperimetric robots consist of multiple inflatable members \cite{usevitch_2020_untethered, stanciu_2026_modular}, while others employ compliant members \cite{hancey_2026_isoperimetric}. Regardless of the type of structural component, these members are bent into planar triangular substructures, that are then assembled to form the faces of the polyhedral structure. Each triangle is equipped with active roller units that translate along its length, enabling individual triangles and the overall robot to be reshaped while preserving a constant perimeter. The triangle arrangement of each tube assures that roller units within each triangle are arranged such that their rotation axes are parallel, thereby avoiding torsion in the tube regardless of the shape the triangle takes. In the case of inflated members, each end of the tube is also sealed and connected to a passive roller unit to maintain structural continuity.

\begin{figure}[]
    \centering
    \includegraphics[width=1\linewidth]{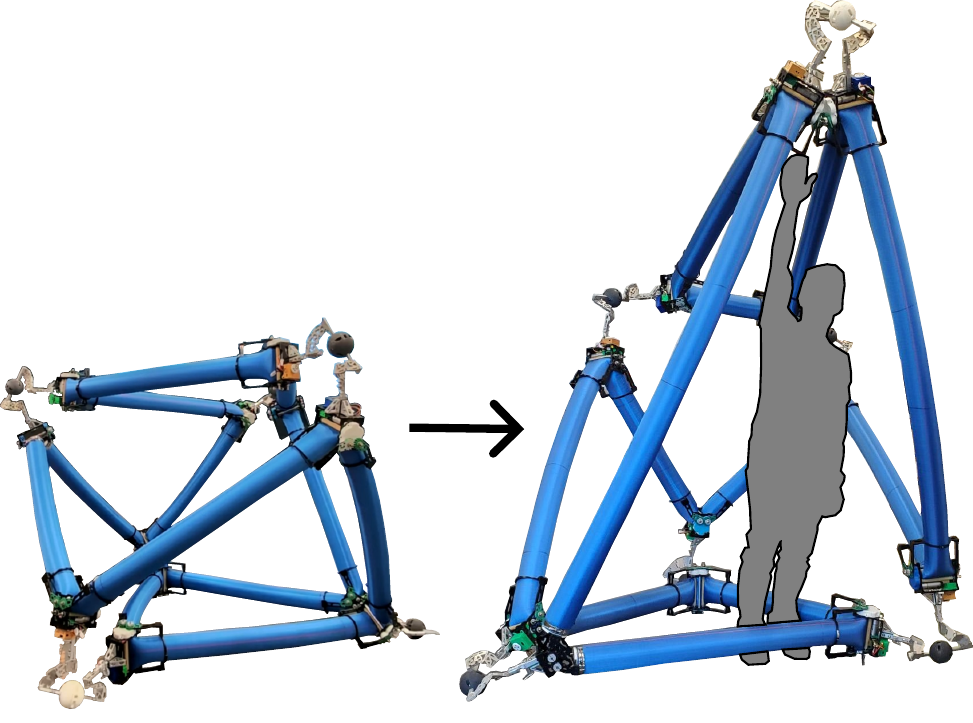}
    \caption{Eulerian-routed, octahedron-shaped truss robot constructed from a single 15~m long tube in its equilateral configuration (left) and with one node translated upward (right). This robot is made up of a single, 15~m long inflated tube, routed through 11 active rollers and one passive roller.}
    \label{fig:single_tube_stretch}
\end{figure}

\begin{figure}[]
    \centering
    \subfloat[]{
        \includegraphics[width=0.5\columnwidth]{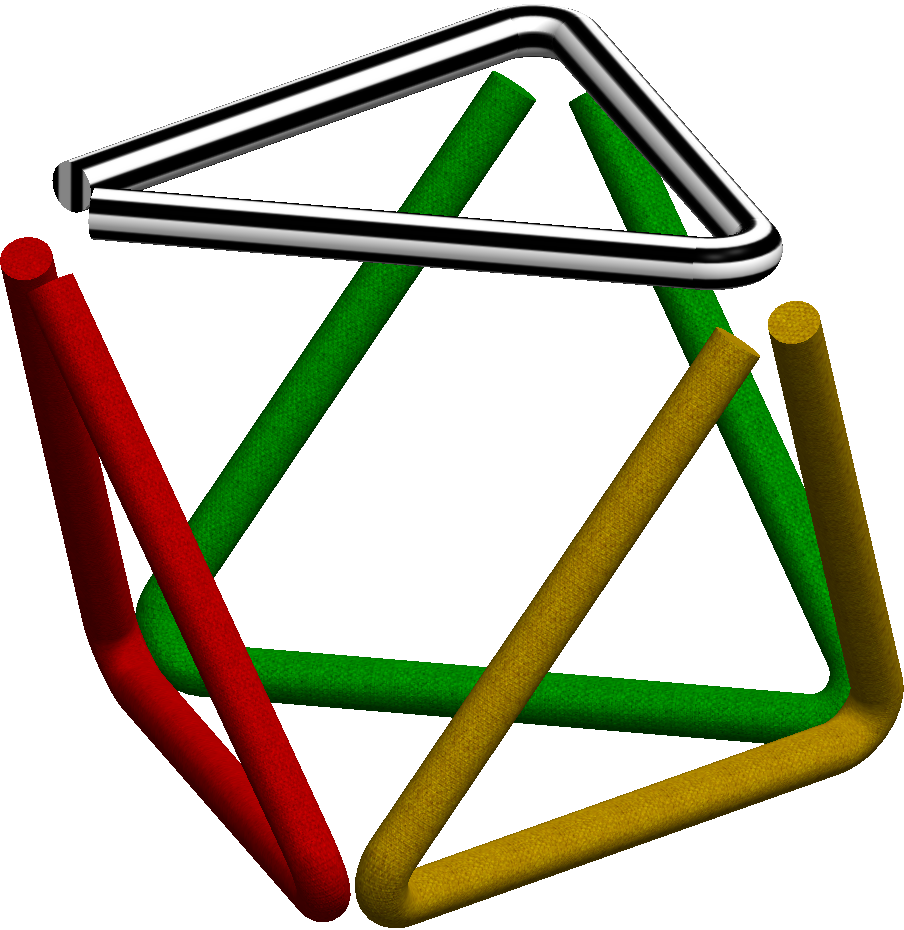}
        \label{fig:discrete_triangle_octahedron}
    }
    
    \vspace{0.5em}
    
    \subfloat[]{
        \includegraphics[width=0.5\columnwidth]{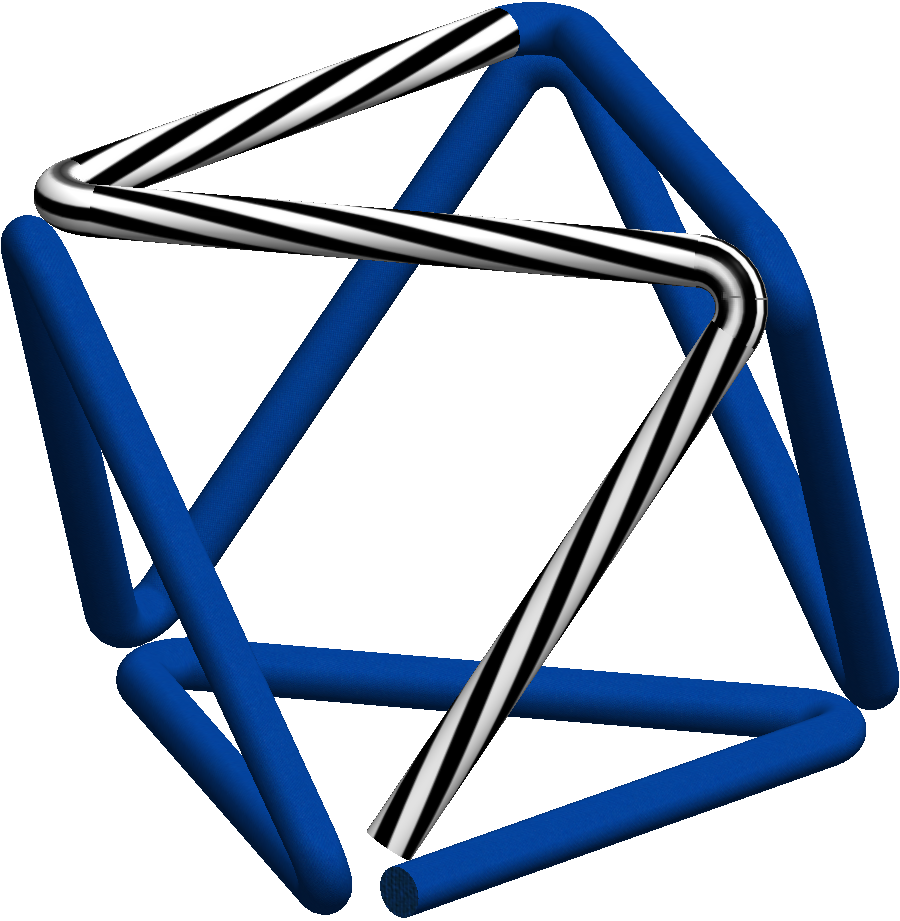}
        \label{fig:single_tube_octahedron}
    }
    
    \caption{Comparison of torsional effects in an octahedron for (a) the discrete-triangle architecture and (b) the continuous single-tube architecture. The surface stripes indicate the orientation of the tube fibers, illustrating the presence or absence of twist induced by multi-plane deformation. In the case of the single-tube octahedron, torsional deformation is present throughout the entire structure.}
    \label{fig:twist_representation}
\end{figure}

While systems using this approach, such as \cite{stanciu_2026_modular}, demonstrate modular assembly and quick replacement of individual triangles in the event of failure, this architecture also introduces inherent limitations. 

The subdivision into discrete triangles constrains geometric reconfiguration since the maximum length of one edge cannot exceed the sum of the other two edges, and it limits the achievable workspace because length redistribution is restricted within individual triangular faces. Moreover, the multi-triangle architecture restricts the set of realizable 3D geometries to those that could only be built with triangles whose members do not share edges. There are 406 possible minimally rigid graphs that consist of 4 to 8 nodes, but only 6 of them can be built from triangles without overlapping edges \cite{usevitch_2025_triangle}. For example, structures like a tetrahedron cannot be constructed using only triangles without overlapping edges. In addition to these limitations, the requirement to individually seal each tube increases system complexity, integration effort, and introduces multiple potential leak points that can compromise the tubes over time.

To address these limitations, this work investigates an alternative isoperimetric architecture in which tube routing follows Eulerian trails. An Eulerian trail is a continuous path through a graph that visits every edge exactly once. Routing a tube along an Eulerian trail can therefore require the tube to bend in multiple planes. For some graphs, this approach reduces the number of required tubes, including the possibility of using a single continuous tube, while maintaining the same total perimeter and allowing length to be redistributed throughout the structure rather than being restricted to individual triangular faces. An Eulerian-routed, single-tube octahedron is shown in Fig.~\ref{fig:single_tube_stretch}. This increased freedom in length redistribution can improve the robot's workspace. Additionally, the Eulerian approach expands the set of graphs that can be physically realized when constructing the robot. Fewer tubes also reduce the number of tube endpoints, thereby reducing the number of required tube seals and allowing the remaining passive rollers to be replaced with actively controlled roller units. This reduces potential failure points while providing additional degrees of freedom for geometric reconfiguration. However, routing the tube through multiple planes introduces torsional loading about its central axis, as shown in Fig.~\ref{fig:twist_representation}. Therefore, we quantify the torsional effects induced by multi-plane bending by characterizing the relationship between twist angle and the resulting torsional load.

\section{Related Work}

Soft robots have gained significant attention due to their inherent compliance, which enables safe human interaction, high strength-to-weight ratios, and compact storage capabilities \cite{trivedi_2008_soft, rus_2015_design}. In parallel, truss structures have been widely studied for their structural efficiency and lightweight properties, with applications spanning space systems \cite{doggett_2002_robotic, gruber_2007_deployable, nunan_2024_tetrahedral, wang_2024_novel}, medical devices \cite{wu_2021_advances}, and robotics \cite{seo_2019_modular}.

The integration of truss structures with robotics has led to the development of VGTs, which achieve morphability through actively controlled member lengths \cite{rhodes_1985_deployable, miura_1985_variable, jeong_2018_variable, spinos_2021_topological}. While effective, VGTs rely on linear actuation, which introduces complexity, limits stroke length, and constrains stowability. Recent work has explored soft truss structures, including large-scale inflatable systems and reduced-member designs \cite{rambold_2023_airtied, rambold_2026_airforce}, highlighting growing interest in lightweight and deployable architectures.

Isoperimetric soft truss robots have been proposed as a soft alternative to VGTs, achieving shape change through redistribution of a constant global perimeter rather than member extension \cite{usevitch_2020_untethered, stanciu_2026_modular, hancey_2026_isoperimetric}. These systems eliminate actuator stroke limitations while improving stowability and workspace. Existing implementations typically rely on discrete triangular substructures, but remain limited by their multi-member architecture.

Reducing the number of members in isoperimetric structures has been identified as a pathway to improving shape-changing capacity. In \cite{usevitch_2020_untethered}, a two-dimensional single-tube isoperimetric planar structure was demonstrated, illustrating the feasibility of global length redistribution within a single continuous member. However, extending this approach to three-dimensional (3D) structures requires multi-plane bending of tubular elements. Prior work has explored robotic systems capable of inducing such multi-modal deformation in inflated tubes \cite{chen_2025_MMSJ}, but not in the context of a larger truss structure.

Out-of-plane bending of slender or continuum structures introduces additional mechanical effects due to geometric nonlinearities. In particular, multi-plane bending can induce torsional loading even in the absence of explicit torsional actuation \cite{renda_2018_discrete}. Understanding these torsional effects is therefore essential for the design and control of reduced-member isoperimetric soft truss robots, which rely on nonplanar tube deformation to achieve their expanded workspace.

In summary, the shape-changing capabilities of isoperimetric truss robots are limited by existing construction methods and by limited understanding of the torsional effects of bending their members out of plane. This paper addresses these limitations through the following contributions:
\begin{enumerate}
    \item We propose Eulerian trails as a routing method for isoperimetric truss robots that expands the set of minimally rigid graphs that can be constructed and allows them to stretch more extensively. 
    \item We create inverse kinematics simulations to evaluate the effects of different routing configurations and twist in the tubes on workspace and manipulability.
    \item We characterize the torsional effects of twist in the tube and determine the additional force from the roller actuators required to induce that twist. 
    \item We demonstrate the feasibility of Eulerian routing by constructing a two-tube tetrahedron robot that performs punctuated rolling locomotion.
    \item We compare a continuous, single-tube octahedron with a discrete-triangle octahedron in shape change and load tests.
\end{enumerate}

\section{Methods}

This section describes the kinematic model we used to represent the truss, the calculation of the tube twist, and the setup of the inverse kinematic simulations. We first review the kinematic model of the truss robot framework and explain how different routing configurations result in different $B^\top$ incidence matrices. We then derive an expression for the angle of twist between two rollers located at the ends of an edge. Finally, we present the objective function and kinematic constraints used in the inverse kinematics algorithm. 

\subsection{Truss Definition and Kinematic Model}

As detailed in \cite{usevitch_2020_untethered}, we model the robot as a graph $G = \{V, E\}$, where the vertices are $V = \{1, ...,n\}$ and the edges are $E = \{\{i,j\}_1,\{i,j\}_2,...\{i,j\}_{n_L} \}$. The length L of an edge is defined as 
\begin{equation}
    L_k = \left\lVert \mathbf{p}_i - \mathbf{p}_j \right\rVert
    \forall\ \{i,j\}_k \in E
\end{equation}
where $\mathbf{p}_i, \mathbf{p}_j \in \mathbb{R}^2$ are the positions of nodes $i$ and $j$, respectively, and $\mathbf{p}_i - \mathbf{p}_j$ represents the vector between the two nodes \cite{usevitch_2020_untethered}.

The rigidity matrix $R(x)$ relates the rate of change of the vertex positions $x \triangleq [\bm{p}_1^\intercal,\bm{p}_2^\intercal, \ldots, \bm{p}_n^\intercal]^\top$ to the rate of change of the edge length $L$ as follows:
\begin{equation}
    \dot{L} = R(x) \dot{x}.
    \label{eq:ldot_R_xdot}
\end{equation}
Constraints imposed on the robot to fix its ground nodes to the world are expressed by:
\begin{equation}
    C\dot{x} = 0
    \label{eq:constraints}
\end{equation}
which is combined with Eq. \ref{eq:ldot_R_xdot} to yield:
\begin{equation}    
    \begin{bmatrix}
    \dot{L} \\
    0
    \end{bmatrix}
    =
    \begin{bmatrix}
    R(x) \\
    C
    \end{bmatrix}
    \dot{x}.
    \label{eq:combined}
\end{equation}
The roller speed $\dot{d}$ of an active node is related to $\dot{L}$ by the relationship:
\begin{equation}
    \dot{L} = B^\top \dot{d}
    \label{eq:ldot_B_ddot}
\end{equation}
where the matrix $B^\top$ $\in \mathbb{R}^{n_L \times n_r}$ is a directed incidence matrix that maps $\dot{d}$ to $\dot{L}$. Each row corresponds to an edge $E$ and each column to a powered roller $r$. Passive rollers are not assigned columns in the \(B^\top\) matrix, since they do not provide actuation and merely connect ends of the tubes. For a roller located between two consecutive edges in an ordered tube routing, the associated column contains \(-1\) for the preceding edge and \(+1\) for the succeeding edge, with zeros elsewhere. Consequently, positive roller motion shortens the preceding edge and lengthens the succeeding edge by equal rates. Each column of \(B^\top\) sums to zero, expressing conservation of total tube length under roller motion. Configurations that have reduced number of tubes due to Eulerian routing replace passive actuators with powered rollers, resulting in $B^\top$ with additional columns. For configurations in which multiple edges are routed by the same tube, the corresponding columns of \(B^\top\) form a contiguous incidence block when the edges are ordered according to the tube routing.

Combining Eq.~\ref{eq:combined} and Eq.~\ref{eq:ldot_B_ddot} yields:
\begin{equation}
    \dot{x} = 
    \begin{bmatrix}
    R(x) \\
    C
    \end{bmatrix}^{-1}
    \begin{bmatrix}
    B^\top \\
    0
    \end{bmatrix}\dot{d} = J(x) \dot{d}
    \label{eq:xdot_and_ddot}
\end{equation}
where $J(x)$ is the Jacobian that relates $\dot{x}$ and $\dot{d}$. 
\subsection{Twist Derivation from Tube Motion}

To characterize the torsional effects that result from twisting in the edge members, we first derive how to calculate twist. As illustrated in Figure~\ref{fig:single_tube_octahedron}, any out-of-plane tube routing can result in torsional deflection of the tube along its long axis. For a static configuration these deflections can be mitigated in any arbitrary configuration of the truss by changing the orientation of the rollers on the tube, defined as the rest state of the structure. However, additional twisting of the tube will occur as the robot changes shape. 

We compute the rotation in each tube arising from motion using the following model. Let $\mathbf{r}_i \in \mathbb{R}^3$ represent the position of roller $i$ in Cartesian space. Note that each vertex of the structure may consist of multiple rollers. The unit vectors corresponding to the tube segments entering and leaving roller $i$ are
\begin{equation}
    \hat{\mathbf{u}}_{\mathrm{in},i}
    =
    \frac{
    \mathbf{r}_i - \mathbf{r}_{i-1}
    }
    {
    \left\|
    \mathbf{r}_i - \mathbf{r}_{i-1}
    \right\|
    },
    \qquad
    \hat{\mathbf{u}}_{\mathrm{out},i}
    =
    \frac{
    \mathbf{r}_{i+1} - \mathbf{r}_i
    }
    {
    \left\|
    \mathbf{r}_{i+1} - \mathbf{r}_i
    \right\|
    }.
\end{equation}
The incoming and outgoing tube directions at a roller define a local routing plane. We compute the unit normal to this plane as
\begin{equation}
    \hat{\mathbf{n}}_i
    =
    \frac{
    \hat{\mathbf{u}}_{\mathrm{in},i}
    \times
    \hat{\mathbf{u}}_{\mathrm{out},i}
    }
    {
    \left\|
    \hat{\mathbf{u}}_{\mathrm{in},i}
    \times
    \hat{\mathbf{u}}_{\mathrm{out},i}
    \right\|
    }.
\end{equation}

\begin{figure}
    \centering
    \includegraphics[width=\linewidth]{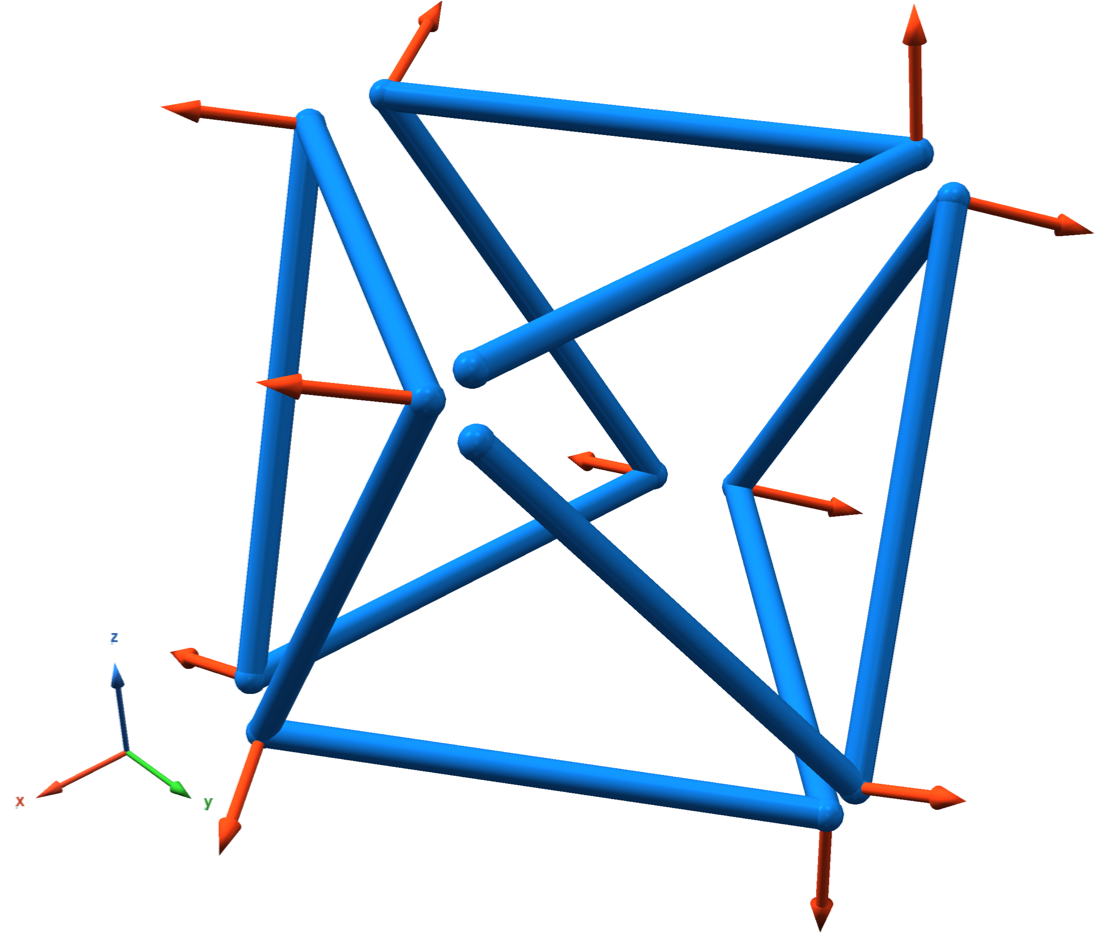}
    \caption{Visualization of a single-tube octahedron (blue) with normal vectors (red) indicating the orientation of each roller plane.}
    \label{fig:corner_arrows}
\end{figure}

We compute the effective torsion of each tube segment by comparing the orientations of the roller planes at the two ends of the segment, as shown in Figure~\ref{fig:corner_arrows}. Because twist is defined about the tube axis, we consider the angle between the unit normal vectors associated with the rollers at each end of the segment. At roller $i$, the normal vector $\hat{\mathbf{n}}_i$ is orthogonal to both tube segments adjacent to that roller by definition of the cross product used to compute it. The same holds for $\hat{\mathbf{n}}_j$ at the opposite end of the segment. Thus, both normal vectors already lie in the plane perpendicular to the tube axis and we need only compare the magnitude of the change in angle within that plane. The unsigned torsion angle is therefore computed directly from the dot product of the unit roller-plane normals:
\begin{equation}
    \alpha_{ij}^{\mathrm{mag}}
    =
    \cos^{-1}
    \left(
    \hat{\mathbf{n}}_{i}^{(ij)}
    \cdot
    \hat{\mathbf{n}}_{j}^{(ij)}
    \right).
\end{equation}
The rest state generally has a nonzero value $\alpha_{ij}^{0,\mathrm{mag}}$, which is used as the reference angle. The motion-induced torsional deflection magnitude is therefore
\begin{equation}
    \Delta \alpha_{ij}^{\mathrm{mag}}
    =
    \left|
    \alpha_{ij}^{\mathrm{mag}}
    -
    \alpha_{ij}^{0,\mathrm{mag}}
    \right|.
\end{equation}
The twist angle can then be normalized by the tube segment length to get the predicted twist in each tube:
\begin{equation}
    \gamma_{ij}
    =
    \frac{
    \Delta \alpha_{ij}^{\mathrm{mag}}
    }
    {
    \ell_{ij}
    },
    \qquad
    \ell_{ij}
    =
    \left\|
    \mathbf{r}_j - \mathbf{r}_i
    \right\|.
\end{equation}
One note is that this model does not account for any torsional shifting that takes place of the nodes relative to the tube. As each roller moves along the tube, the torsional deflection in that edge can be passed through the roller to the neighboring segment. In practice, that means the twist of each tube tends to become evenly distributed throughout the structure, not constricted to individual segments. As a result, this model is conservative when used as a constraint for inflated-tube structures. For compliant beam structures as in \cite{hancey_2026_isoperimetric}, this model matches the physical behavior in that twist will not tend to be distributed across edges during operation.

\subsection{Inverse Kinematics Control}
\label{subsec:inverse_kinematics}

We developed an inverse kinematics (IK) algorithm to determine the feasible motion of the truss robot under its geometric, kinematic, and structural constraints. The algorithm computes the required roller actuator speeds to achieve a prescribed motion of one vertex of the structure while maintaining tube-length conservation and satisfying constraints on ground contact, structural stability, member length, and allowable twist. Mathematically, we control the robot to achieve a target velocity at a subset of the nodes by solving the following optimization problem:
\begin{equation}\label{eq:IK_optimization}
\begin{alignedat}{2}
\min_{\dot{x}} \quad & \|R(x_t)\dot{x}\|^2 \\[2pt]
\text{s.t.} \quad 
& S_{\text{loop}} R(x) \dot{x} = 0, \\[1pt]
& C_{\text{move}}\dot{x} = b_\text{move}, \\[1pt]
& C_{\text{fixed}}\dot{x} = 0, \\[1pt]
& {\lambda}_\text{crit}(x_t + \dot{x} \Delta t) > {\lambda}_\text{threshold}, \\[1pt]
& l_{\text{smallest}}(x_t + \dot{x} \Delta t)  > l_{\text{min}},\\
& \gamma_{\text{smallest}}(x_t + \dot{x} \Delta t)  > \gamma_{\text{min}}
\end{alignedat}
\end{equation}
$ S_{loop} R(x) \dot{x} = 0$ is the loop length conservation constraint. It enforces the conservation of the total length of each tube.

where $S_{\text{loop}} \in \mathbb{R}^{m_c \times n_E}$ is a configuration-dependent loop-membership matrix. Each row of $S_{\text{loop}}$ contains binary entries that identify the edges belonging to the corresponding loop $c$, such that the selected edge-length rates sum to zero and thereby preserve the loop perimeter.

$B^\top$ and $S_{\text{loop}}$ are both determined by the tube routing through the graph but describe complementary aspects of the routing. $B^\top$ describes the transfer of tube length between consecutive edges at each roller actuator, whereas $S_{\text{loop}}$ identifies the set of edges that belong to each individual tube. Thus, when the edges are ordered according to the tube routings, the rows of $S_{\text{loop}}$ correspond to the edge sets represented by the incidence blocks of $B^\top$. Specifically, a tube routed along $k$ edges produces a $k \times (k-1)$ block in $B^\top$.

$C_\text{move}\dot{x} = b_{move}$ is the motion constraint. It prescribes the velocity of the node acting as the end-effector.

$C_\text{fixed}\dot{x} = 0$ is the ground constraint. It fixes the positions of the ground-contacting nodes by constraining their velocities to zero along one or more of the $x$, $y$, and $z$ axes. 

$\lambda_{\text{crit}} > \lambda_{\text{threshold}}$ is an eigenvalue constraint that ensures that the graph remains infinitesimally rigid~\cite{zelazo_decentralized_2013}. For a given truss embedding in n-dimensional space, there exist 2*n eigenvalues of the rigidity matrix that are equal to zero and represent the rigid-body constraints. Therefore, the scale of the 2*n+1 smallest eigenvalue (4th for 2D space, or 7th for 3D space) gives a measure of the rigidity by indicating how close to a singularity (loss of an additional degree of freedom) the structure is. The eigenvalue constraint ensures this critical eigenvalue of $R(x)$ remains strictly above a prescribed threshold, which is set to $0.05$ in this work, and preserves the overall conditioning of the structure.

$l_{\text{smallest}} > l_{\text{min}}$  ensures that all member lengths remain above a minimum allowable value, where $l_{\text{min}}$ is defined as $10\%$ of the nominal member length.

$\gamma_{\text{smallest}} > \gamma_{\text{min}}$ is the twist constraint. It requires the twist per unit length in each segment of tube to remain above a minimum value, typically determined by the torsion characteristics of the tube material.

\paragraph{Implementation in Simulation} 

Throughout this work we use the inverse kinematics to model the motion of the robot over time. This algorithm is used throughout the simulations presented in this work, with the prescribed end-effector motion and relevant constraints modified according to the application.

The nodal velocity $\dot{x}$ is determined using Sequential Least Squares Programming (SLSQP) algorithm by minimizing the squared norm of the member length rates while satisfying the following equality and inequality constraints:
\begin{equation}
    x_{t+1}=x_t+ \dot{x} \Delta t
\end{equation}
At each simulation step,  One consequence of the simulation update step, which simply applies $\dot{x}dt$ to advance the system to the next set of positions, is numerical drift in the perimeter of the structure. This occurs even with the perimeter constraint because the $R(x)$ used to enforce that constraint is only valid at the current set of positions $x_t$. As soon as the structure propagates to the next timestep, a new rigidity matrix represents the structure. For small displacements, this effect is greatly reduced because $R(x)$ remains essentially the same between subsequent positions. As a result, we imposed a bound of $d_{max}$ = 1~cm on the permissible displacement of each node, resulting in the speed limit $v_{max} = d_{max}/\Delta t$. Whenever any predicted node displacement exceeded the limit $x_{max}$, all node velocities were scaled by:
\begin{align}
    s = \frac{v_{max}}{max\|\dot{x}_{t}\|}, \\
    \dot{x}_{scaled} = s\dot{x_t}.
\end{align}
This approach proved effective even at the extremes of the robot workspace where the structure approached a singular configuration and the rigidity matrix became increasingly poorly conditioned, with the potential for large changes with small motions.

\section{Achievable Truss Shapes}

Eulerian routing enables a greater number of possible robotic configurations compared with the more constrained case of triangle-partitioned structures. An Eulerian trail is a route through a graph that visits every edge exactly once. An open Euler trail begins and ends at two distinct odd-degree nodes, whereas a closed Eulerian trail, or Eulerian circuit, begins and ends at the same node and requires all nodes to have even degree. For a graph with $k$ odd degree vertices, the minimum number of Eulerian trails that include all edges is equal to $max\{k/2, 1\}$ \cite{bondy2008graph}.

To count the number of achievable truss robot shapes, we first enumerate the 3D minimally rigid graphs with 4 to 8 nodes using Henneberg steps. Following the procedure in~\cite{bartzos_2018_maximal}, we begin with the complete 4-node $K_4$ graph (tetrahedron) and recursively add edges using H1 and H2 operations to generate all graphs up to 8 nodes. Isomorphic graphs are subsequently removed from the candidate set.

We then organize the candidate graphs according to the minimum number of Eulerian trails required to construct them. As shown in Table~\ref{tab:achievable_shapes}, all 406 minimally rigid graphs can be constructed using either one tube forming an Eulerian circuit or two to four tubes forming open Eulerian trails, whereas only 6 configurations are achievable using multiple triangles. The column reporting triangle-decomposable minimally rigid graphs was taken from~\cite{usevitch_2025_triangle}. These results show that Eulerian routing substantially increases the variety of Isoperimetric robots that can be constructed. 

\begin{table}[H]
\centering
\caption{Number of non-isomorphic minimally rigid 3D topologies with a given number of nodes, classified by construction using discrete-triangular units or by the minimum number of tubes required to realize all graph edges.}
\small
\resizebox{\columnwidth}{!}{%
\begin{tabular}{ccccccc}
\toprule
Nodes & MR Graphs & \makecell{Triangle\\Decomposable} &
\makecell{One\\Tube} &
\makecell{Two\\Tubes} &
\makecell{Three\\Tubes} &
\makecell{Four\\Tubes} \\
\midrule
4 & 1   & 0  & 0  & 1   & 0  & 0\\
5 & 1   & 0  & 1  & 0   & 0  & 0\\
6 & 4   & 2  & 2  & 1   & 1  & 0\\
7 & 26  & 1  & 10 & 13  & 3  & 0\\
8 & 374 & 3  & 85 & 190 & 89 & 10\\
\bottomrule
\end{tabular}%
}
\label{tab:achievable_shapes}
\end{table}

\section{Effects of Routing on Performance}

\subsection{Workspace as a Function of Configurations and Twist}

\subsubsection{2D Workspace as a Function of Routing}

We now show how non-triangle routings of the structural member changes the reachable shapes of a robot architecture. To study this effect, we created a two-dimensional simplified model of the truss robot consisting of 6 nodes and 9 edges to explore its achievable workspace for different reduced member configurations. 

We use the reachable workspace of the top node of the robot as a proxy for achievable robot shapes. In the simulation we fully constrain the bottom left node while allowing the bottom right node to move horizontally. Then, we command the top node to move along 30 equally spaced radial paths until the optimizer violates one of the constraints listed in Eq.~\ref{eq:IK_optimization}. The endpoints of the top node's paths were used to construct a 2D polygon, whose area was computed with the shoelace formula \cite{lee_2017_shoelace} and served as a metric to compare workspace.

\begin{figure}
    \centering

    \begin{subfigure}[t]{\linewidth}
        \centering
        \includegraphics[width=.9\linewidth]{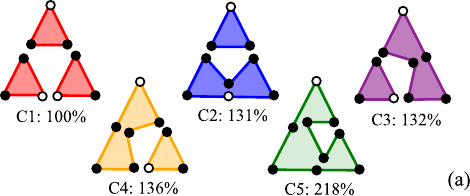}
        \label{fig:2d_routings}
    \end{subfigure}

    \vspace{0.75em}

    \begin{subfigure}[t]{\linewidth}
        \centering
        \includegraphics[width=1\linewidth]{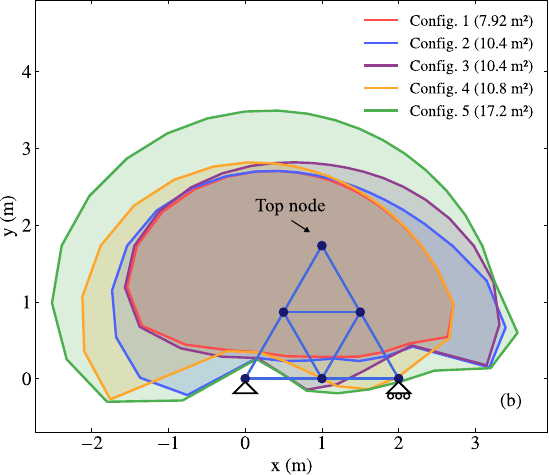}
        \label{fig:2d_workspace_comparison}
    \end{subfigure}

    \caption{(a) Tube routing for each of the five different configurations of the 2D case with area ratios relative to the discrete-triangles case of Configuration 1. Black dots represent active rollers (actuators that feed tube material) and white dots represent passive rollers (joints that connect tube ends). (b) Top node workspace area comparison for the five configurations. The bottom left node was modeled as a pin support, while the bottom right node was modeled to be a roller support that permitted horizontal motion.}
    \label{fig:2d_workspace}
\end{figure}

The results in Fig.~\ref{fig:2d_workspace}a confirm that the workspace area of the top node increases when the truss robot is composed of a reduced subset of tubes rather than discrete triangular sections. This increase is attributed to the robot's ability to redistribute tube material between a larger group of edges. Configurations 2-4, each employing two tubes, increased the workspace area by at most a factor of 1.36 when compared to Configuration 1. In contrast, Configuration 5, which consists of a single continuous tube routed through all the triangles, produced the largest workspace area, exceeding that of Configuration 1 by a factor of 2.18.

Placement of the connected edges also influences the shape of the workspace. It can be seen that Configuration 1's workspace is equivalent to the intersection of the workspaces of Configurations 2-4. The additional area outside this intersection is generated by the combined tubes, with each configuration extending the workspace in the direction of where those connected loops are located on the robot: Configuration 4 extends the workspace to the left, Configuration 3 to the right, and Configuration 2 downward. The relatively isotropic workspace of Configuration 5 demonstrates that a single continuous tube routing provides the greatest versatility, maintaining a large reachable workspace.

\subsubsection{2D Manipulability Comparison}
The routing of the tubes through the structure also changes the achievable velocities of each node. This is quantified through the manipulability ellipsoid,  defined in \cite{yoshikawa_1990_translational} as
\begin{equation}
    \dot{p}_{tip}^\top (J_{tip}^{\dagger})^\top J_{tip}^{\dagger} \dot{p}_{tip} \leq 1.
    \label{eq:Jacobian}
\end{equation}
where $J_{tip}$ is a subset of the Jacobian J defined in Eq.~\ref{eq:xdot_and_ddot}, consisting of the rows corresponding to the velocity of the robot's end-effector node. For the planar case, this results in a $2 \times n_r$ Jacobian, producing a 2D manipulability ellipse. For example, the tip Jacobian of the top node (in this case node 6) for the 2D case of Config. 1 is computed as $J_{tip} = [[n-1,:], [2*n-1,:]]$ where $n$ is the total number of nodes. 

\begin{figure}
    \centering
    \includegraphics[width=1\linewidth]{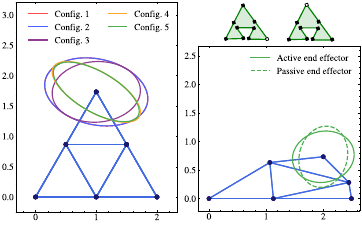}
    \caption{Manipulability ellipses for (a) a 2D truss robot at its equilateral position, and (b) the single-tube configuration with an active end effector (top left) and passive end effector (top right) displaced downward and to the right.}
    \label{fig:2d_manipulability}
\end{figure}

Fig.~\ref{fig:2d_manipulability} shows that the shape and orientation of the manipulability ellipse depend on routing symmetry and the placement of constraints. Fig.~\ref{fig:2d_manipulability}a illustrates these ellipse characteristics for the robot in its initial position and after it moves downward and to the right. Routings that exhibit vertical symmetry (Configurations 1 and 2) have the most dexterity as their overlapping ellipses encompass all others. Asymmetric routings have ellipses skewed toward the direction with the greatest number of connected edges (i.e., the ellipses in Configurations 4 and 5 are tilted up and to the left). 

Figure~\ref{fig:2d_manipulability}b shows that the location of the active and passive nodes also influences the shape of the manipulability ellipse. For example, Configuration 5 exhibits a more isotropic ellipse when its top-node end effector is an active roller actuator (left) than when it is a passive roller (right). These results suggest that the robot's manipulability is affected both by routing configuration and location of the passive roller actuator.

\subsubsection{3D Workspace as a Function of Routing and the Effect of Twist}
\begin{figure}
    \centering

    \begin{subfigure}[t]{\linewidth}
        \centering
        \includegraphics[width=\linewidth]{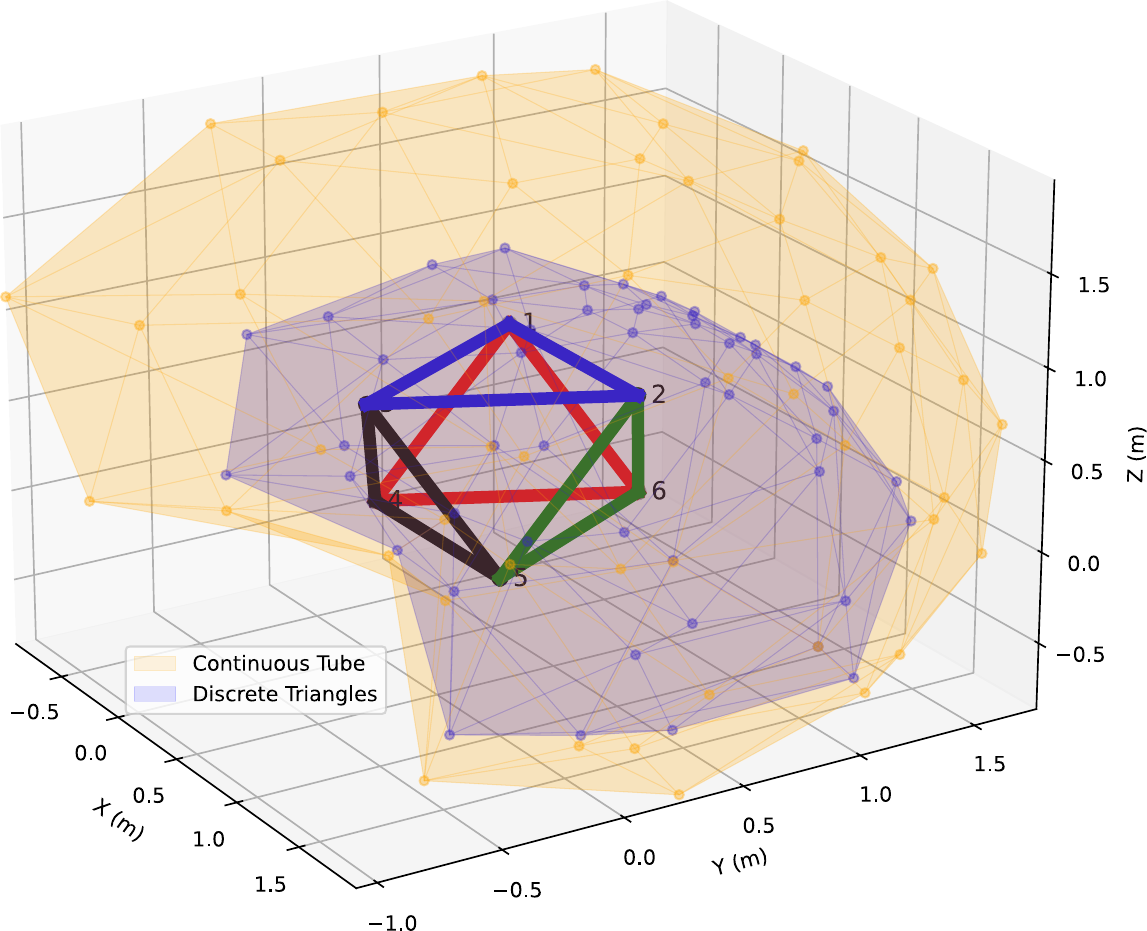}
        \caption{}
        \label{fig:configuration_comparison}
    \end{subfigure}

    \vspace{0.75em}

    \begin{subfigure}[t]{\linewidth}
        \centering
        \includegraphics[width=\linewidth]{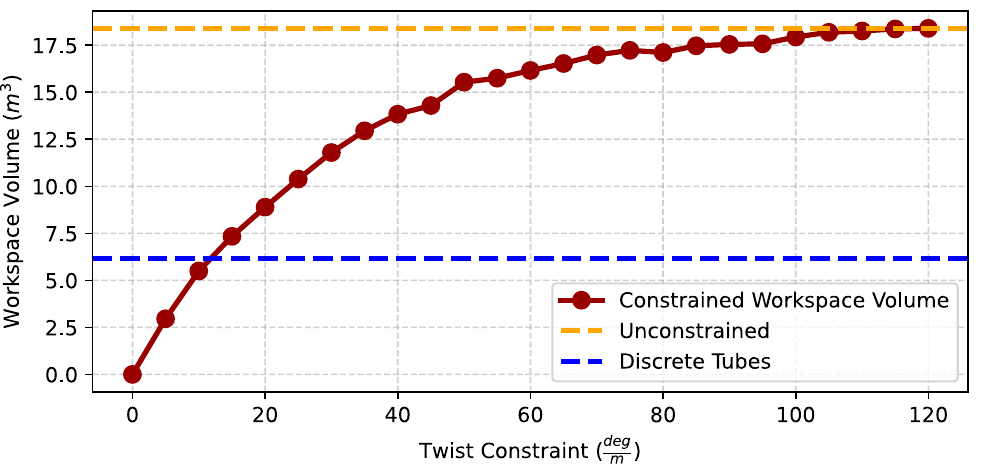}
        \caption{}
        \label{fig:workspace_volume_comparison}
    \end{subfigure}

    \caption{(a) Workspace comparison between single-tube and discrete octahedra when moving node 2. Node 4 is fully constrained, node 5 is fixed in y and z, and node 6 is fixed in z. The maximum workspace volumes are $18.26~\mathrm{m}^3$ for the single-tube octahedron and $6.15~\mathrm{m}^3$ for the discrete-tube octahedron, a ratio of 2.96 to 1.0. (b) Single-tube workspace volume as a function of twist when moving node 2.}
    \label{fig:3d_workspace}
\end{figure}

For 3D structures, the workspace size is also a function of the twist constraint on each tube segment. To compare this effect, we look at an octahedron comprised of a single tube. For zero allowable twist, a single-tube octahedron is incapable of movement; any possible motion would require one or more tube segments to undergo torsion in some fashion. However, as the twist constraint is relaxed, the workspace volume increases rapidly. This is illustrated in Figure~\ref{fig:3d_workspace}. The break-even point for a single-tube octahedron to have the same workspace volume as a discrete-tube structure is approximately 15 $\frac{deg}{m}$ under the conservative twist constraint described previously. During the regime of 0-40 $\frac{deg}{m}$, the single-tube workspace increases to double that of the discrete tubes.

\section{Mechanics Model of Twist}

In this section we examine the effect of axial twist on the inflatable tube used as a continuous, nonplanar structural member. We first discuss an experimental technique to measure the behavior, and show that the twisting tube acts primarily as a linear torsion spring. We then present an empirical model that shows how the stiffness of the tube is affected by twisted length and pressure.  Finally we relate the twisting behavior of the robot to the increased load on the motor required to achieve the twisting. 

\subsection{Torsional Loading}

\begin{figure}
  \centering
  \includegraphics[width=\linewidth]{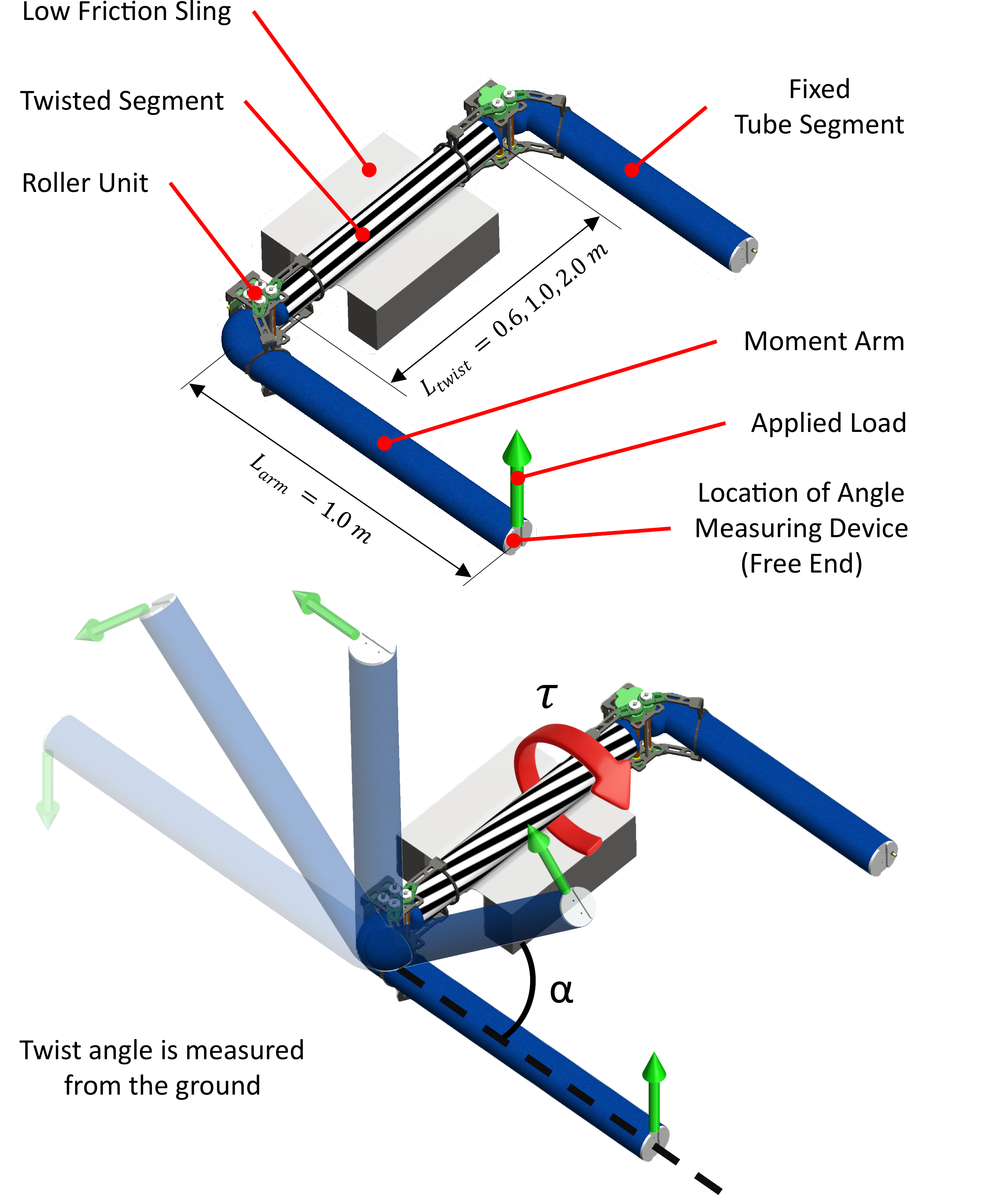}
  \caption{Experimental setup for quantifying the torsional load induced in twisted members by out-of-plane bending of the tube.}
  \label{fig:experimental_setup}
\end{figure}

We constructed an experimental setup to characterize the torsional effects induced by out-of-plane bending of tubular segments. The tube is a commercially available discharge hose manufactured with an outer Nylon layer and sealed with an airtight polyurethane inner lining \cite{stanciu_2026_modular}. As illustrated in Fig.~\ref{fig:experimental_setup}, it is constrained such that its free end can rotate through $0^\circ \leq \alpha \leq 180^\circ$, inducing torsional loading in the twisted segment. The length of the twisted segment, $L_{\text{twist}}$, can be adjusted by transferring length to and from the fixed segment using a roller unit, enabling testing over a range of 0.6 (the minimum distance before collision of two roller units) to 2.0 m. A digital angle gauge (AngleCube by iGaging) is attached at the free end, and a 25-pound load cell measures an applied load, $F$, with the pull direction maintained perpendicular to the moment arm at all times. This setup enables simultaneous measurement of the twist angle, denoted by $\alpha$, and the corresponding resisting torque, denoted by $\tau$.

Since the moment arm rotates in a vertical plane, its weight contributes an opposing moment that affects the measured torque $\tau$ from $0^\circ \le \alpha < 90^\circ$, an additional moment from $90^\circ < \alpha \le 180^\circ$, and no additional moment at $90^\circ$ . To account for this effect, the applied load at $\alpha = 0^\circ$ is taken as the total weight $W$ of the moment arm, angle measuring device, and associated components. The vertical component of this weight is then subtracted from all subsequent measurements, resulting in an effective force of $F - W\cos(\alpha)$. Accordingly, the resisting torque is computed as
\begin{equation}
\tau = \left(F - W\cos(\alpha)\right)L_{\text{arm}},
\end{equation}
where $L_{\text{arm}} = 1.0~\text{m}$ is the constant moment arm. We conducted experiments for three twisted segment lengths (0.6, 1.0, and 2.0 m) and three internal pressures ($P = 27.6, 55.2,$ and $82.8~\text{kPa}$) to assess the influence of length and pressure on the torsional response.

\begin{figure*}[htbp]
  \centering
  \includegraphics[width=1\textwidth]{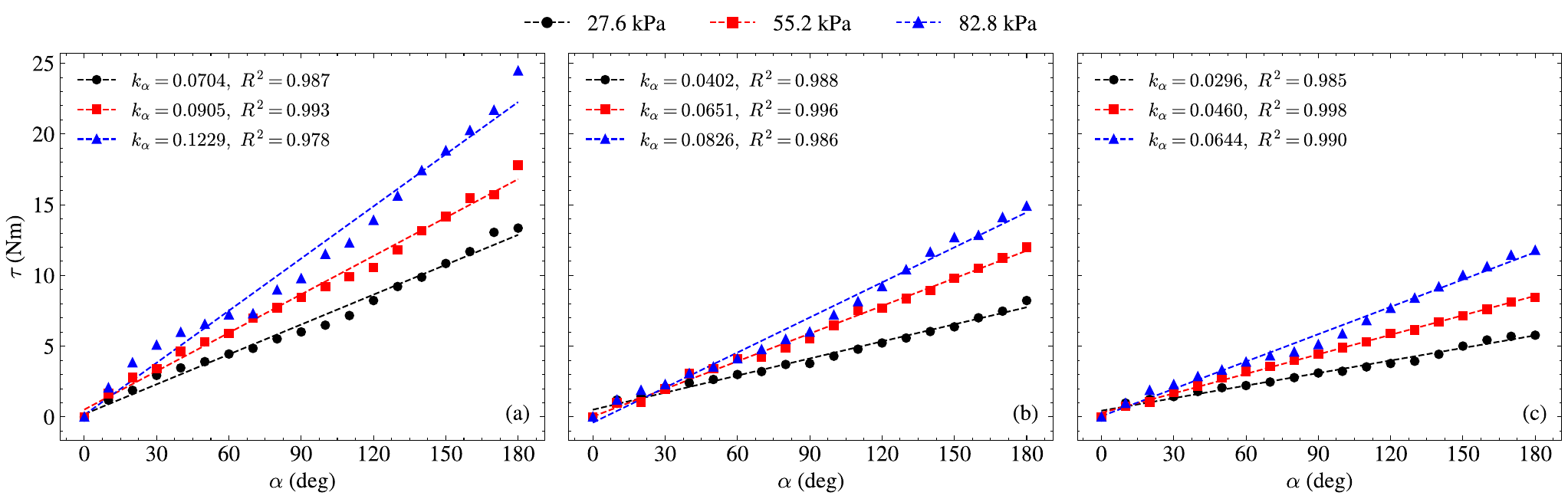}
  \caption{Resisting torque $\tau$ as a function of twist angle $\alpha$ for three twisted segment lengths ($L_{\text{twist}} = 0.6 (a), 1.0 (b), 2.0 (c)$ m) under internal pressures of 27.6, 55.2, and 82.8 kPa.}
  \label{fig:twist_data_results}
\end{figure*}

Figure~\ref{fig:twist_data_results} shows the resisting torque $\tau$ as a function of twist angle $\alpha$ for three twisted segment lengths ($L_{\text{twist}} = 0.6, 1.0,$ and $2.0~\text{m}$) and three internal pressures ($P = 27.6, 55.2,$ and $82.8~\text{kPa}$). For all tested configurations, the resisting torque increases approximately linearly with twist angle.

To determine the torsional stiffness for each combination of twisted segment length and internal pressure, linear fits were applied to the $\tau$--$\alpha$ curves shown in Fig.~\ref{fig:twist_data_results}. The slope of each fitted line was taken as the torsional stiffness.

Increasing the twisted segment length decreases the torsional stiffness, indicating that shorter segments provide greater resistance to torsional deformation. For example, at $P = 28~\text{kPa}$, the stiffness decreases from 0.0704 to 0.0296~N$\cdot$m/deg as $L_{\text{twist}}$ increases from 0.6 to 2.0~m, corresponding to a 58\% reduction. Torsional stiffness also increases with internal pressure for all tested segment lengths, indicating that pressurization increases the torsional rigidity of the tube.

\subsection{Torsional Stiffness Model}

In this section we fit a theoretical model describing the mechanics. This model allows the generalization of our experimental results to future materials. We use a torsional stiffness model that is based on the classical expression for the torsional stiffness of a beam\cite[Eq.~(4-7)]{budynas2020shigley},
\begin{equation}
k_{t} = \frac{GJ}{L},
\end{equation}
where $G$ is the shear modulus, $J$ is the polar moment of inertia, and $L$ is the length of the twisted segment. Motivated by this inverse dependence on length, we developed an empirical model to describe the measured torsional stiffness over the tested range of pressures and twisted segment lengths. Because only three pressure levels were evaluated, the pressure dependence was approximated using a first-order relationship:
\begin{equation}
k_{\alpha} \approx \frac{aP}{L_{\text{twist}}} + b,
\end{equation}
where $P$ is the tube pressure, $L_{\text{twist}}$ is the twisted segment length. The parameters $a$ and $b$ are fitted to our experimental data, resulting in $a = 0.0007$ and $b = 0.026$. This expression should therefore be interpreted as an empirical approximation within the tested pressure and length ranges rather than evidence of a generally linear relationship between torsional stiffness and pressure.

\begin{figure}
    \centering

    \begin{subfigure}[t]{\linewidth}
        \centering
        \includegraphics[width=1\linewidth]{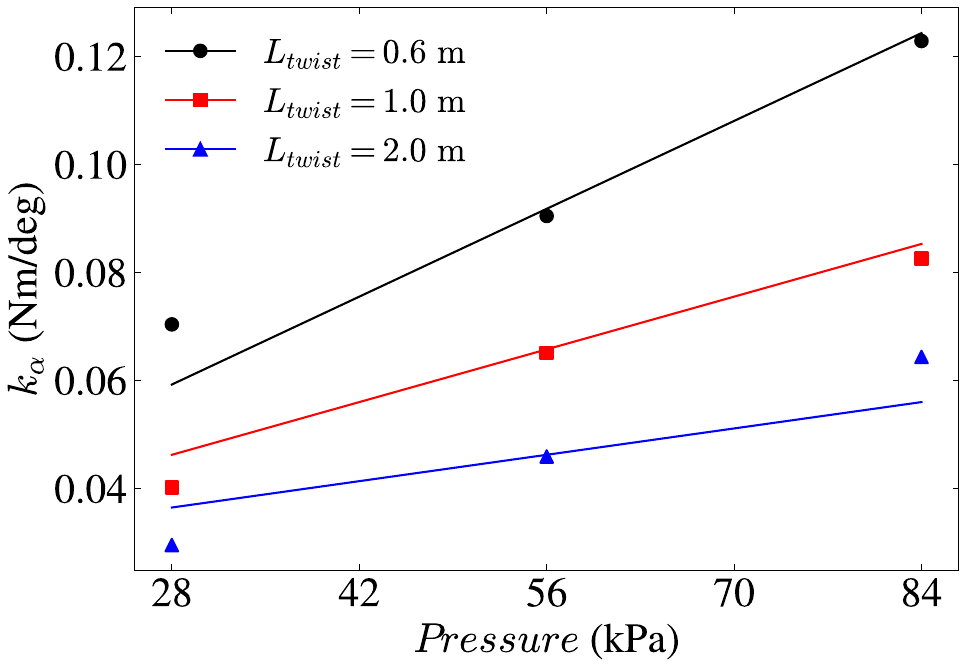}
        \label{fig:model_vs_pressure}
    \end{subfigure}

    \begin{subfigure}[t]{\linewidth}
        \centering
        \includegraphics[width=1\linewidth]{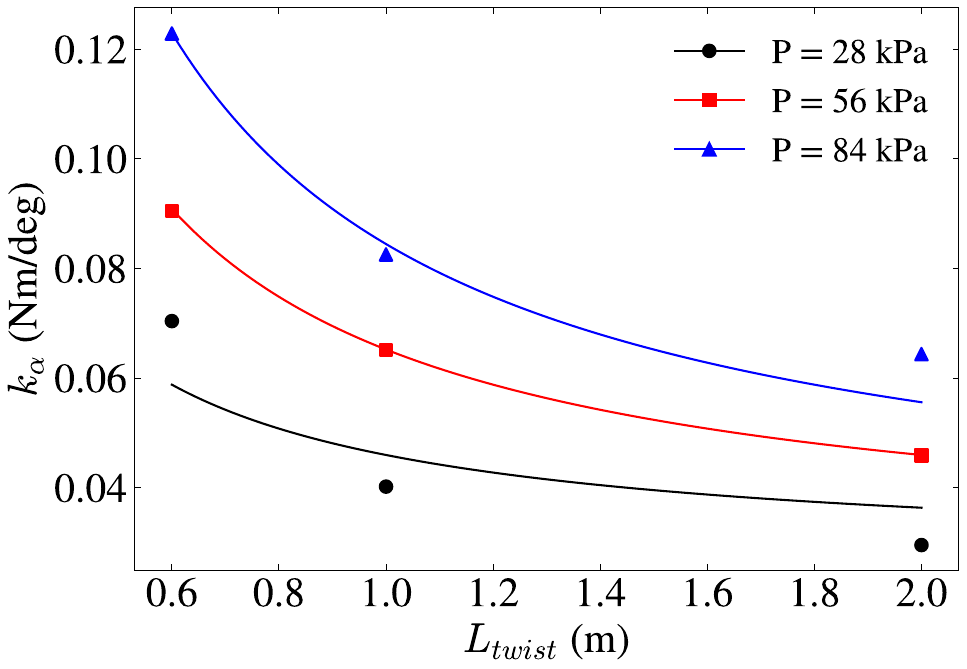}
        \label{fig:model_vs_twisted_length}
    \end{subfigure}

    \caption{Experimental data and empirical model showing the relationship between torsional stiffness and (a) internal pressure and (b) twisted segment length. Markers represent experimentally measured values, while solid curves represent the fitted stiffness model.}
    \label{fig:torsional_stiffness_model}
\end{figure}

Fig.~\ref{fig:torsional_stiffness_model} shows the predicted stiffness based on the experimentally-fitted linear stiffness values. The empirical model captures the overall increase in torsional stiffness with pressure and decrease in torsional stiffness with twisted segment length. The global fit produces an $R^2$ value of 0.955, and provides a useful first-order estimate of torsional loading through $\tau_{\mathrm{twist}}=k_{\alpha}\alpha$ over the tested parameter range.

\subsection{Twist-Inducing Force from Rollers}

Using the torsional stiffness model, we now estimate the additional force that active rollers must exert to induce twist in the tube while in motion. In the discrete-triangle architecture, the active roller units must overcome the forces resulting from the internal pressure in the tube to translate. In the single continuous-tube architecture, they additionally must overcome the force required to twist the tube during multi-plane bending. Quantifying this additional force is essential to determine whether the torsional loading significantly increases the force that the active roller units must exert during actuation.

In an idealized system free from external forces, the virtual work performed by the roller during translation must equal the virtual work done by the torsional loading in the tube, meaning
\begin{equation}
F_{\mathrm{roller}}\,\dot{p} = \tau_{\mathrm{twist}}\,\dot{\alpha},
\end{equation}
where $F_{\mathrm{roller}}$ is the linear force exerted by an active roller on the tube, $\dot{p}$ is the roller velocity along the tube, $\tau_{\mathrm{twist}}$ is the torque generated by twisting the tube, and $\dot{\alpha}$ is the angular twist rate. Since $\tau_{\mathrm{twist}} = k_{\alpha}\alpha$, the required roller force becomes
\begin{equation}
F_{\mathrm{roller}} = k_{\alpha}\alpha\frac{d\alpha}{dp},
\end{equation}
where $\alpha$, $\dot{\alpha}$, and $\dot{p}$ are obtained from the IK simulation. 

\begin{figure}[htbp]
  \centering
  \includegraphics[width=\linewidth]{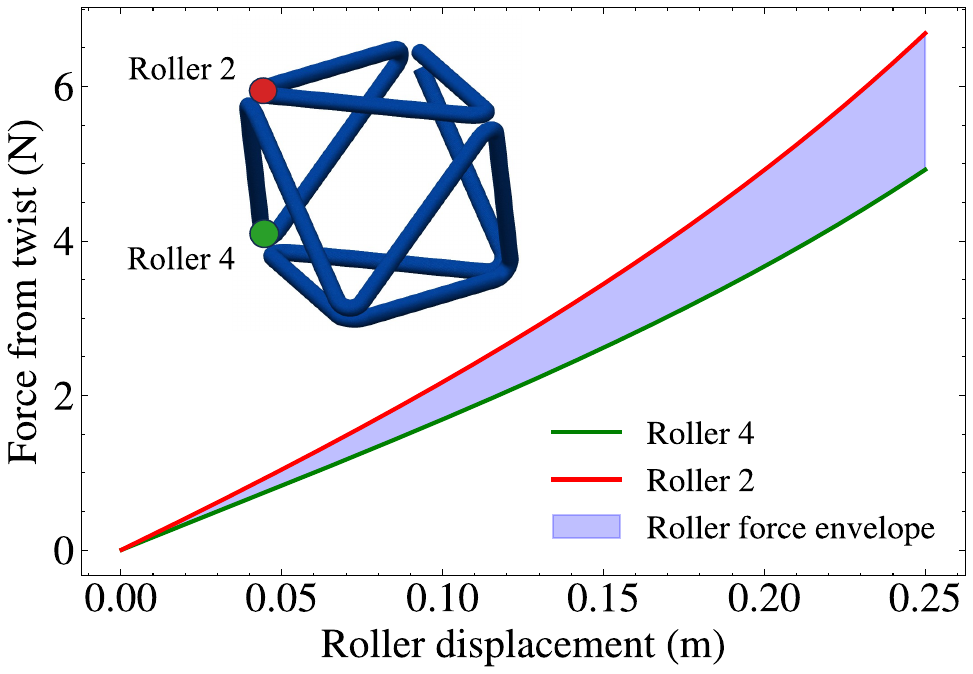}
  \caption{Force envelope showing the predicted force required to induce tube twist as a function of roller displacement. The highest- and lowest-force active roller units are highlighted on the octahedron.}
  \label{fig:force_envelope}
\end{figure}

We evaluate the force to induce twist in an octahedron truss robot constructed with a single 15~m long tube. Fig.~\ref{fig:force_envelope} shows that the force required to induce twist for this system varies from 0 to 6.7~N when an individual roller is commanded to translate 0.25~m in the IK simulation. The simulation assumes an initially untwisted octahedron, with each trajectory computed by translating a single active roller while all remaining roller units remain fixed at their initial positions. This work considers only the case of isolated individual roller motion, since the torsional work resulting from the simultaneous motion of multiple rollers cannot be uniquely attributed to any single roller.

For our physical prototype, we obtained the corresponding motor torque by multiplying the roller force by the roller shaft radius of 19.5~mm ~\cite{stanciu_2026_modular} and dividing by the 1.6:1 gear reduction. The resulting additional motor torque from the maximum predicted force of 6.7~N is approximately 0.082~N$\cdot$m, corresponding to roughly 5.4\% of our motor's rated torque of 1.5 N$\cdot$m. This additional load was enough to trigger the motor drivers' thermal protection when performing extended locomotion tests, causing them to stop until the drivers had time to cool.

\section{Physical Prototypes}

\subsection{Double-Tube Tetrahedron}

To prove the feasibility of constructing Eulerian-trail-routed structures, we built a truss robot following a graph that would require non-planar bending of its members. One shape enabled by allowing twisting of the tubes is the tetrahedron, which is the only minimally rigid 3D graph with four nodes. Because it has four nodes with degree 3, the robot cannot be formed using a single member and instead requires a minimum of two Eulerian trails. Consequently, it is constructed using two 3.7~m long tubes pressurized at 82.8~kPa and four active rollers.

\begin{figure*}
    \centering
    \includegraphics[width=1\linewidth]{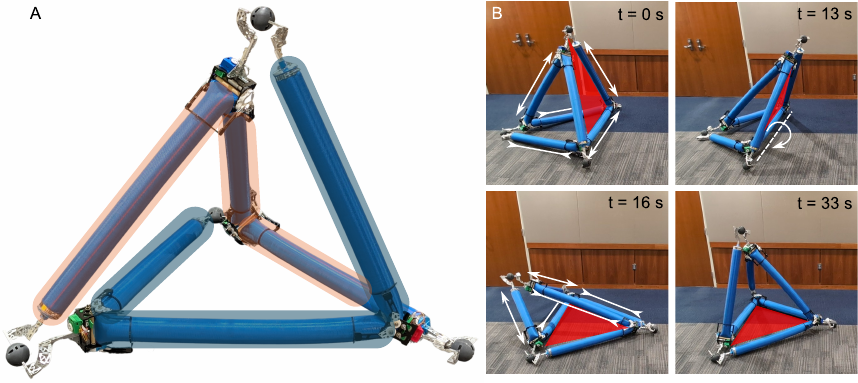}
    \caption{(a) The tetrahedron is built with two tubes (marked with orange and blue highlights) and four active rollers. (b) Locomotion by rolling. Arrows indicate how the tubes elongate and contract. One face is highlighted red to show different orientations. }
    \label{fig:tetrahedron_locomotion}
\end{figure*}

We demonstrate tetrahedron locomotion by rolling in Fig. \ref{fig:tetrahedron_locomotion} and Supplementary Video S1. Using forward kinematic control, we sent heuristically-determined speed commands to the rollers to specify which edges extend or contract. To begin rolling onto a face, the two vertical edges of that face are extended until the center of mass moves beyond the base edge, causing the robot to tip onto the new face. Afterwards, all edges return to their zero positions, and the process is repeated for a different face. The tetrahedron rolled forward at approximately 3.4~cm/s. 

\subsection{Single-Tube Octahedron Shape Change Tests}

\begin{figure*}[htbp]
  \centering
  \includegraphics[width=\linewidth]{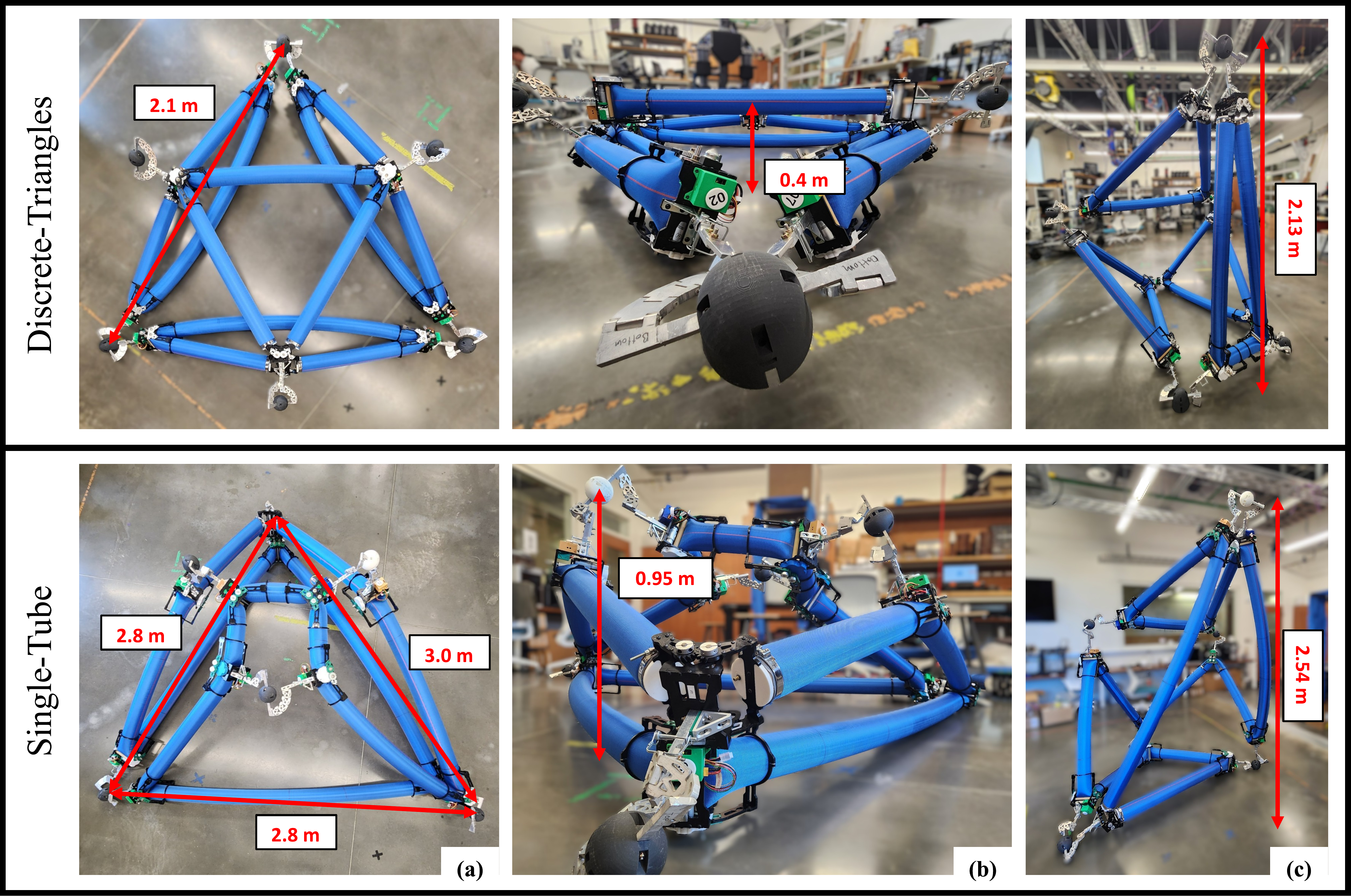}
  \caption{Comparison of the discrete-triangle and single-tube octahedron architectures. (a) Maximum achievable surface area for a single face. (b) Height of the lowest achievable pose. (c) Maximum height of a raised vertex.}
  \label{fig:approach_comparison}
\end{figure*}

We also constructed an octahedral robot that is comprised of a single, continuous structural member. The tube is 15 m long, and makes up all sides of the octahedron. The robot consists of 11 active roller actuators and 1 passive roller unit. 

We use this octahedron shape to directly compare two robots that are the same shape and size but have a different routing of structural members throughout them. We compare our single-tube octahedron with an octahedron made up of 4 discrete triangles, similar to the robot introduced in \cite{usevitch_2020_untethered}. Our primary method is to compare the set of achievable shapes that these two different architectures of robots could achieve. 

We use a forward kinematics (FK) approach by sending position commands to individual rollers. The target positions were determined heuristically to produce either the tallest or shortest shapes that each robot could achieve before buckling. An IK approach was also explored, as shown in the Supplementary Videos S2 and S3. Both robots were pressurized to 84 kPa during testing.

Our first experiment was to cause the robot to shrink its height while spreading itself out along the ground. The results demonstrate that the single-tube architecture provides substantially greater tube-length redistribution than the discrete-triangle architecture. Consequently, the single-tube octahedron achieves a significantly larger ground-contact surface area. As shown in Fig.~\ref{fig:approach_comparison}a, the side lengths of the ground face for the single-tube octahedron are 2.8, 3.0, and 2.8~m, whereas the discrete-triangle octahedron forms an equilateral triangle with side lengths of 2.1~m. This corresponds to ground-face areas of 3.55~m$^2$ and 1.91~m$^2$, respectively, representing an 86\% increase for the single-tube architecture. The ability to redistribute tube length throughout the entire structure, rather than within individual triangular units, enables this increase in achievable ground-contact area. However, despite the larger ground-contact area, the minimum achievable height of the single-tube octahedron is greater than that of the discrete-triangle architecture, as shown in Fig.~\ref{fig:approach_comparison}b. This difference arises because discrete triangles can fold nearly flat as opposed to a single tube that experiences twist, which introduces restorative forces that keep the single tube from compacting down into a single plane.

Our second experiment is to measure the maximum achievable height to which the robot can raise one of its vertices before any member buckles. Again, the results demonstrated the increased shape change capability enabled by the single-tube architecture. As shown in Fig.~\ref{fig:approach_comparison}c, the discrete-triangle octahedron achieved a maximum raised-node height of 2.13~m, whereas the single-tube octahedron reached 2.54~m, corresponding to a 19\% increase. This improvement is again attributed to the ability of the single-tube architecture to redistribute tube length from the entire structure rather than being constrained to individual triangular units.

\subsection{Octahedron Loading Tests}

\begin{figure}[htbp]
  \centering
  \includegraphics[width=\linewidth]{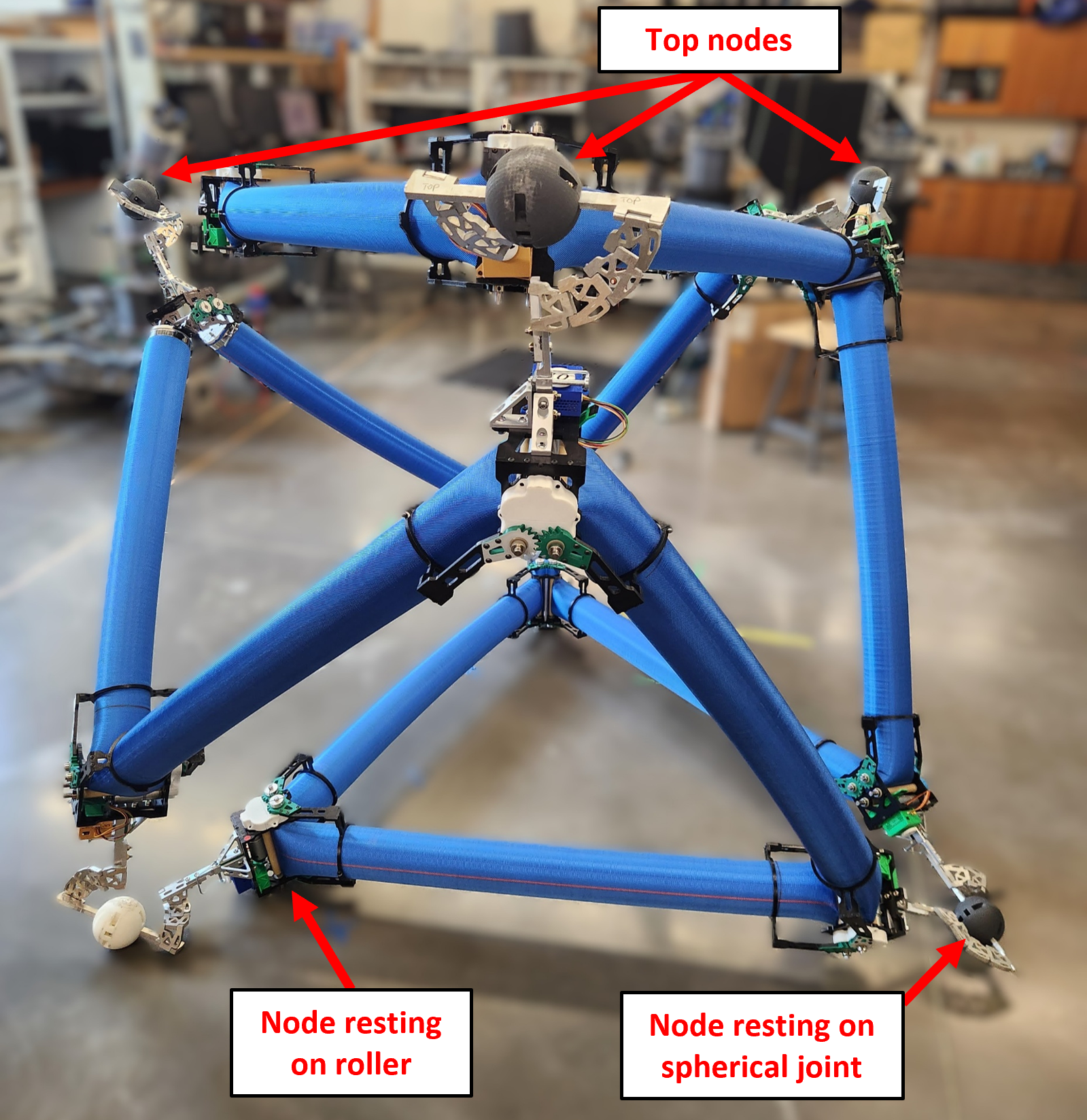}
  \caption{Geometric asymmetry inherent to the single-tube octahedron architecture. Buckets were hung from the top spherical joints for the loading test.}
  \label{fig:single_tube_asymmetry}
\end{figure}

We also examine the effect on the Eulerian-path architecture in terms of the overall strength of the robot. For the load test setup, we placed the robot in a state where all edges were of equal length and placed sandbags on all bottom nodes to prevent them from losing ground contact. We hung buckets from each of the top nodes and incrementally added weight plates until any member buckled. We evaluated loading for both a single top node and all top nodes simultaneously at five different internal pressures: 28, 42, 56, 70, and 84 kPa.

\begin{figure}
  \centering
  \includegraphics[width=\linewidth]{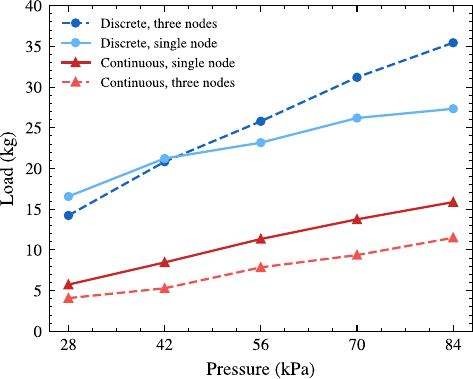}
  \caption{Mean load-bearing capabilities of the discrete-triangle and continuous single-tube octahedron architectures.}
  \label{fig:loading}
\end{figure}

Comparing the load-bearing capacity between the single-tube and multiple-triangle architectures reveals the structural tradeoffs introduced by replacing multiple discrete tubes with a single continuous tube. As shown in Fig.~\ref{fig:loading}, the single-tube configuration was, on average, weaker by 53.2\% under single-node loading and 70.6\% under simultaneous three-node loading as compared to the discrete configuration.

One cause of the reduced load-bearing performance of the single-tube architecture is the geometric asymmetry resulting from the differing orientations of the roller units at each node. Fig.~\ref{fig:single_tube_asymmetry} illustrates how the compliance of the tube material allows the structure to sag, causing some nodes to rest on rollers that provide uniform ground contact while others rest on spherical joints. Loading through these spherical joints introduces additional bending moments, reducing the overall stability of the structure. In contrast, the discrete-triangle architecture exhibits a more symmetric load path.

The load-bearing capacity of the single-tube architecture is further reduced by the replacement of three passive roller units with active units. Because the active roller units are almost twice as heavy as the passive units \cite{stanciu_2026_modular}, the structure must support a greater portion of its own weight, reducing the payload it can support. This additional mass also decreases the strength-to-weight ratio of the structure. The single-tube octahedron has a total mass of 34.3~kg and supports a maximum load of 47.6~kg under simultaneous loading of all three top nodes at an internal pressure of 84~kPa, corresponding to a supported-load-to-structural-mass ratio of 1.39:1.

\section{Conclusion}

We proposed that Eulerian routing could enable isoperimetric robots to use a wider range of graph structures and expand their capabilities. For graphs with four to eight nodes, the number of feasible minimally rigid graphs increased from 6 to 406 when Eulerian trails were used. In inverse kinematics simulations, the end-effector workspace more than doubled when the structure was routed with a single continuous tube and tube twist was unconstrained. Whether twist can be treated as unconstrained depends on the tube’s material properties. The manipulability ellipse was found to be a function of both symmetrical routings and the position of the passive roller within the structure. We characterized the tube’s torsional behavior and found that its stiffness was inversely proportional to twisted length and directly proportional to pressure. To demonstrate physical feasibility, we constructed a tetrahedron from two tubes and demonstrated punctuated rolling locomotion. Comparing a single-tube octahedron with a discrete-triangle octahedron showed that Eulerian routing can increase weight through additional active rollers and reduce load-bearing capacity with asymmetrical routing. The motors also require additional torque to induce twist in the tube. However, the single-tube octahedron had a greater range of shape reconfiguration. Future work could explore graphs and routings optimized for specific tasks and improve the roller design to account for asymmetrical loading.

\section*{Acknowledgments}
We thank the Project Support Center for its assistance with the experimental setup. This work was supported by NASA under Grant No. 80NSSC26K0260.

\bibliographystyle{IEEEtran}
\bibliography{bibliography}

\vfill
\end{document}